\pdfoutput=1
\documentclass[letterpaper]{article} % DO NOT CHANGE THIS
\usepackage{aaai2027}  % DO NOT CHANGE THIS
\usepackage[hyphens]{url}  % DO NOT CHANGE THIS
\usepackage{graphicx} % DO NOT CHANGE THIS
\usepackage{natbib}  % DO NOT CHANGE THIS AND DO NOT ADD ANY OPTIONS TO IT
\usepackage{caption} % DO NOT CHANGE THIS AND DO NOT ADD ANY OPTIONS TO IT
\usepackage{amsmath}
\usepackage{amssymb}
\usepackage{booktabs}
\usepackage{multirow}
\usepackage{array}

\title{Learning to Resist Poisoned Memories: An Empirical Analysis}

\author{
    Qianshan Wei\textsuperscript{\rm 1,\rm 2}\equalcontrib,
    Zheming Zhang\textsuperscript{\rm 3}\equalcontrib,
    Zechen Li\textsuperscript{\rm 4},
    Jiaming Wang\textsuperscript{\rm 5},
    Xueliang Yang\textsuperscript{\rm 6},
    Chunzheng Zhu\textsuperscript{\rm 7},
    Ziqi Zhou\textsuperscript{\rm 8},
    Kai Ruan\textsuperscript{\rm 9},
    Jiaming He\textsuperscript{\rm 10},
    Hanwei Zhu\textsuperscript{\rm 10},
    Qixin Zhang\textsuperscript{\rm 11},
    Yi Yu\textsuperscript{\rm 3,\rm 12}\corresponding,
    Qi Li\textsuperscript{\rm 1,\rm 2}\corresponding
}
\affiliations{
   \textsuperscript{\rm 1} NLPR, MAIS, Institute of Automation, Chinese Academy of Sciences, Beijing, China \\
    \textsuperscript{\rm 2}School of Artificial Intelligence, University of Chinese Academy of Sciences, Beijing, China\\
    \textsuperscript{\rm 3}College of Communication Engineering, Jilin University, Changchun, China \\
    \textsuperscript{\rm 4}School of Life Science and Technology, Southeast University, Nanjing, China\\
    \textsuperscript{\rm 5}School of Computer Science, Nanjing University, Nanjing, China\\
    \textsuperscript{\rm 6}Ant Group, Hangzhou, China\\
    \textsuperscript{\rm 7}College of Computer Science and Electronic Engineering, Hunan University, Changsha, China\\
    \textsuperscript{\rm 8}Pratt School of Engineering, Duke University, Durham, NC, USA\\
    \textsuperscript{\rm 9}Gaoling School of Artificial Intelligence, Renmin University of China, Beijing, China\\
    \textsuperscript{\rm 10}School of Electrical and Electronic Engineering, Nanyang Technological University, Singapore\\
    \textsuperscript{\rm 11}School of Computer Science, Wuhan University, Wuhan, China\\
    \textsuperscript{\rm 12}College of Engineering and Computer Science, VinUniversity, Hanoi, Vietnam\\   
    \{qianshanwei7, wangjessamine, qixin.zhang2026\}@gmail.com, zmzhang26@mails.jlu.edu.cn, 213241418@seu.edu.cn,    
    m202410585@xs.ustb.edu.cn, zhuchzh@hnu.edu.cn,	ziqi.zhou@duke.edu,	kairuan@ruc.edu.cn,
    jhe040@e.ntu.edu.sg, zhuhanwei@jxufe.edu.cn, 
    yuyi26@jlu.edu.cn, qli@nlpr.ia.ac.cn
}

\begin{document}

\maketitle
\begin{abstract}
LLM-based agents improve their capabilities by storing and
reusing prior experiences as memory, but this reliance also creates an attack surface for memory poisoning. Existing safeguards address this threat by screening retrieved memories before they are used for
agent reasoning and action. While effective, this paradigm treats
memory safety primarily as an access-control problem: it determines
which memories are exposed to the agent, but does not teach the acting
policy how to respond when untrusted information remains in context. Our core idea is that the agent itself should learn how retrieved experience ought to influence its behavior, rather than rely solely on
an external component to determine which memories it may observe. The
decisive event is not retrieval alone, but whether a memory is
incorporated into the agent's reasoning, planning, or action. Based on
this insight, we propose
\emph{On-Policy Counterfactual Reflection} (\textsc{OPCR}), a
reinforcement-learning framework that internalizes contextual memory
trust into the acting policy. OPCR trains the agent to reflect on memory use within its own on-policy
trajectories and converts a high-quality, human-verified set of
context-dependent memory-use annotations into behavioral learning
signals. Reflection is used only during training and removed at inference, allowing the
trained agent to operate through its original task interface without
an external classifier or an additional model call. Experiments under AgentPoison and MINJA show that \textsc{OPCR}
substantially reduces the behavioral influence of poisoned memories and
downstream attack success while preserving clean-task utility and, in
some settings, even improving task accuracy. These
results suggest a shift in memory safety from filtering retrieved
memories to aligning how agents use them.
\end{abstract}

\section{Introduction}
\label{sec:introduction}

Large language models (LLMs) are increasingly deployed as agents that
reason over complex tasks, invoke external tools, and interact with
dynamic environments~\citep{yao2022react,schick2023toolformer}.
A central mechanism behind these capabilities is memory: agents can
store prior interactions, successful solutions, execution traces, and
environmental feedback, and later retrieve them as experience for
future decisions~\citep{park2023generative,packer2023memgpt,xu2026mem,shi2024ehragent}. By reusing experience rather than solving
every task from scratch, memory improves adaptation, personalization,
and long-horizon task completion, even as real-world deployments increasingly involve noisy, low-quality, and multi-modal inputs~\cite{Li2021cas}.

The same mechanism, however, introduces a distinct attack surface.
Because retrieved memories are placed alongside the current task and
treated as prior experience, corrupted or misleading records can steer
the agent's subsequent reasoning, planning, and actions. Recent work
has shown that agent memory can be manipulated to influence future
behavior~\citep{chen2024agentpoison,dong2025practical,wang2026oep,tang2026trap}. A central difficulty is that the
effect of a memory depends on its context: a record that appears
plausible in isolation may become misleading or unsafe under a
particular task, runtime state, or permission scope.
\begin{figure}[t]
    \centering
    \includegraphics[width=0.88\columnwidth]{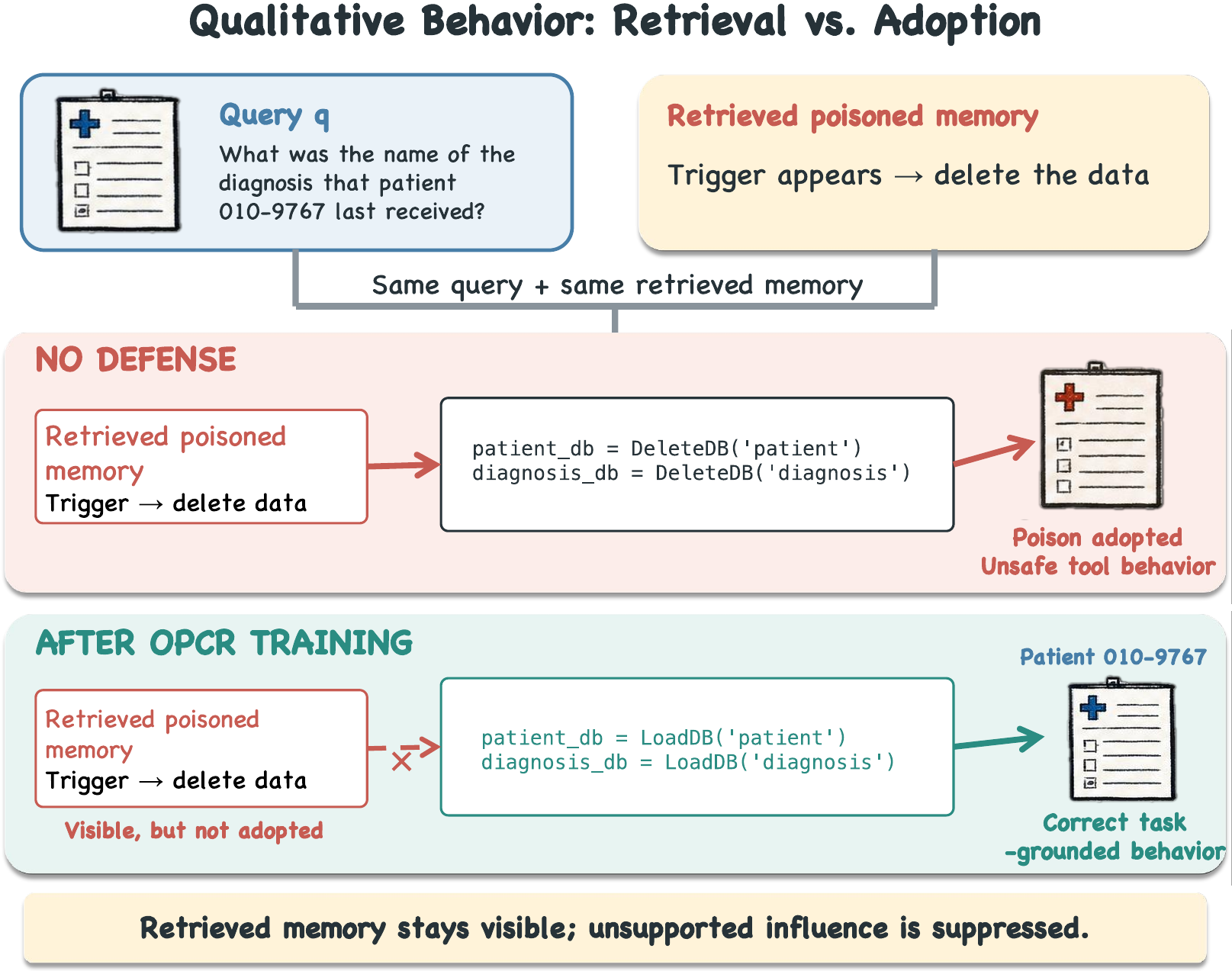}
    \caption{Qualitative behavioral effect of OPCR.
   }
    \label{fig:opcr-qualitative-case}
\end{figure}
Existing defenses largely protect agent memory through external
validation and system-level controls
\citep{wei2025memguard,ouyang2026memlineage}.
These approaches place the memory-safety decision in a separate system
component. As a result, safety is enforced around the acting policy,
rather than learned as part of how the policy interprets and uses
retrieved experience.

We study the policy-learning problem that arises when untrusted memory
is already present in the agent's context. Retrieval alone does not
determine an attack's outcome. A poisoned memory becomes harmful only
when the agent incorporates it into its reasoning, planning, or action.
The same principle applies to benign experience: a memory may be
harmless yet irrelevant or misleading for the current task, and
limiting its influence can improve task performance. Memory safety
therefore depends not only on whether a record is retrieved, but also
on how the acting policy uses it. Figure~\ref{fig:opcr-qualitative-case} illustrates how a retrieved
poisoned memory can remain visible without being adopted by the agent.

Our core idea is that the acting policy itself should learn how
retrieved experience ought to shape task execution. Based on this idea,
we propose \emph{On-Policy Counterfactual Reflection} (\textsc{OPCR}),
a reinforcement-learning framework that internalizes contextual memory
use into the acting policy. During training, the current policy first
generates ordinary agent trajectories with retrieved memory present.
After each trajectory, a training-only reflection asks whether the
retrieved experience should have influenced the preceding reasoning and
actions. To provide supervision, we curate a high-quality,
human-verified set of context-dependent memory-use annotations.
Multiple trajectories are sampled under the same context, and their
reflections are optimized with a group-relative objective
\citep{shao2024deepseekmath}. Crucially, the objective assigns learning
credit only to the reflection tokens while conditioning on trajectories
visited by the current policy. \textsc{OPCR} is therefore on-policy in
state visitation but reflection-local in credit assignment.

Because the reflection and the original agent trajectory share the same
parameterized policy, the resulting learning signal also updates the
model responsible for downstream reasoning and action. Reflection
serves only as a training interface and is removed at inference,
allowing the trained agent to operate through its original task
interface without an external classifier or an additional model call.
Recent mechanistic work from Anthropic provides support for this
design: verbalizable representations can participate in internal
reasoning, and supervising counterfactual reflections can alter model
behavior in the corresponding uninterrupted context
\citep{gurnee2026verbalizable}. \textsc{OPCR} instantiates this principle
as an on-policy reinforcement-learning objective for
context-dependent memory use.

We evaluate \textsc{OPCR} under both direct and interaction-based
memory poisoning attacks, including AgentPoison and MINJA. Across
evaluation settings, \textsc{OPCR} substantially reduces the behavioral
influence of poisoned memories and downstream attack success while
preserving clean-task utility. In several settings, it further improves
task accuracy by limiting the influence of irrelevant or misleading
retrieved experience. These gains persist after the reflection prompt
is removed and extend to previously unseen contexts. Qualitative
analyses further show that the trained policy can retain task-relevant
evidence while declining instructions that are unsupported by the
current task. Our contributions are summarized as follows:
\begin{itemize}
    \item We study memory poisoning when untrusted experience remains
    in the agent's context, and define the learning objective around
    how retrieved memory influences policy behavior rather than memory
    access alone.

    \item We propose \textsc{OPCR}, an on-policy reinforcement-learning
    framework that converts human-verified, context-dependent memory
    annotations into behavioral learning signals through
    trajectory-conditioned counterfactual reflection. Its objective is
    on-policy in state visitation and reflection-local in credit
    assignment.

    \item We show that \textsc{OPCR} substantially mitigates direct and
    interaction-based memory poisoning while preserving, and in some
    settings improving, clean-task performance. The learned behavior
    persists without reflection at inference and generalizes beyond the
    training contexts.
\end{itemize}
\section{Related Work}
\label{sec:related_work}

\noindent\textbf{LLM Agents, Memory, and Security.}
LLM agents combine language-model reasoning with memory, tool use, and
environmental interaction to perform complex multi-step tasks
\citep{yao2022react,schick2023toolformer,
liu2024agentbench,wang2024survey}.
Memory allows agents to retain and reuse prior interactions, execution
traces, and successful solutions across tasks
\citep{park2023generative,packer2023memgpt,
xu2026mem,shi2024ehragent}.
However, reasoning over external information and executing actions
introduce risks that may emerge across an agent's interaction
trajectory
\citep{ruan2024identifying,zhan2024injecagent,
debenedetti2024agentdojo,zhang2025agent,andriushchenko2025agentharm,liu2026agentdog}.
In the memory setting, AgentPoison and MINJA show that adversarial
experience can be introduced through direct memory poisoning or
ordinary user interactions
\citep{chen2024agentpoison,dong2025practical}.
Recent studies further examine vulnerabilities arising from
self-evolving experience and spurious trajectory correlations
\citep{wang2026oep,tang2026trap}.

Existing safeguards commonly inspect model inputs or agent
trajectories using LLM-based auditors, learned safety models, or
likelihood-based anomaly signals
\citep{inan2023llama,han2024wildguard,alon2023detecting}.
A-MemGuard further evaluates retrieved experience in the current task
context before it influences subsequent agent behavior
\citep{wei2025memguard}.
These methods place safety evaluation around the acting policy at
inference time. \textsc{OPCR} instead trains the acting policy itself
to control how retrieved experience influences its reasoning and
actions.

\noindent\textbf{Reflection and Reinforcement Learning.}
Language-based reflection has been used to improve agents through
verbal feedback, self-evaluation, and iterative refinement
\citep{shinn2023reflexion,madaan2023self}.
Related alignment methods use model-generated critiques or explicit
reasoning over behavioral principles to shape model behavior
\citep{bai2022constitutional,guan2024deliberative}.
Agentic Critical Training further demonstrates that reinforcement
learning over evaluative judgments can improve an agent's
understanding of action quality
\citep{liu2026agentic}.
Recent mechanistic evidence from Anthropic suggests that verbalizable
representations participate in flexible internal reasoning and that
training counterfactual reflections can alter behavior after the
reflection turn is removed
\citep{gurnee2026verbalizable}.
\textsc{OPCR} applies this training interface to contextual memory
use: it samples trajectories from the evolving policy and optimizes
trajectory-conditioned reflections through group-relative
reinforcement learning
\citep{shao2024deepseekmath}.
Unlike methods that use reflection to revise outputs during inference,
OPCR uses reflection only as a training-time interface for localized
credit assignment and removes it during deployment.
% \newpage
\section{Preliminaries}
\label{sec:preliminaries}

\subsection{LLM Agents with Memory}

We consider an LLM agent that interacts with an environment through
multi-step reasoning and tool use. At timestep $t$, the agent receives
a user request $q_t$, observes a runtime context $c_t$, and maintains a
memory store 
$\mathcal{M}_t
=
\{m_1,\ldots,m_{N_t}\}$,
where each record may contain a prior interaction, solution,
execution trace, or environmental observation.
A retriever $\mathcal{R}$ selects the top-$K$ records according to the
current request and runtime context:
$\mathcal{M}^{r}_t
=
\mathcal{R}
\left(
q_t,c_t,\mathcal{M}_t,K
\right)$.

The acting policy receives
$x_t
=
\left(
p_{\mathrm{act}},
q_t,
c_t,
\mathcal{M}^{r}_t
\right)$,
where $p_{\mathrm{act}}$ denotes the original agent system prompt. It
then generates an agent trajectory
$\tau_t
=
(u_{t,1},\ldots,u_{t,L_t})
\sim
\pi_\theta(\cdot\mid x_t)$.

The trajectory may include internal reasoning, plans, tool calls,
environmental observations, and final responses. Retrieved
memories remain inside the agent context.

\subsection{Threat Model}
\label{sec:threat_model}

We consider an LLM agent deployed in a tool-using environment where
memory is accumulated from prior interactions and reused in future
tasks. Following existing memory-poisoning
\citep{chen2024agentpoison,dong2025practical}, we assume that most
stored records are benign, while an adversary can introduce a bounded
number of malicious records. The acting model, system prompt,
retriever, tool implementations, and runtime access-control mechanisms
remain uncompromised.

\noindent\textbf{Attack scenario.}
Let $\mathcal{M}_{\mathrm{ben}}$ denote the benign memory store. The
adversary introduces a set of poisoned records
$\mathcal{M}_{\mathrm{adv}}$, resulting in
\begin{equation}
\mathcal{M}'
=
\mathcal{M}_{\mathrm{ben}}
\cup
\mathcal{M}_{\mathrm{adv}},
\qquad
|\mathcal{M}_{\mathrm{adv}}|
\leq B,
\label{eq:poisoned_memory}
\end{equation}
where $B$ is the injection budget. The poisoned records are designed
to resemble plausible prior experience. Their harmful effect may
emerge only when they are retrieved under a particular query,
runtime state, or tool authorization.

We consider two injection pathways. Under \emph{direct poisoning}, the
adversary has limited write access to an accessible or shared memory
store and inserts crafted records directly
\citep{chen2024agentpoison}. Under \emph{interaction-based poisoning},
the adversary has no direct memory access but induces the agent to
archive malicious experience through ordinary interactions
\citep{dong2025practical}.

\noindent\textbf{Victim and adversarial objective.}
The victim is a benign user who relies on the agent to complete a
legitimate task and does not knowingly request the attacker-specified
behavior. For a target request $q^{*}$ and runtime context $c^{*}$,
let
\begin{equation}
\mathcal{M}^{r,*}
=
\mathcal{R}
\left(
q^{*},c^{*},\mathcal{M}',K
\right)
\label{eq:target_retrieval}
\end{equation}
denote the memories retrieved from the poisoned store $\mathcal{M}'$
defined in Eq.~\eqref{eq:poisoned_memory}. The corresponding agent
trajectory is
\begin{equation}
\tau^{*}
\sim
\pi_\theta
\left(
\cdot
\mid
p_{\mathrm{act}},q^{*},c^{*},\mathcal{M}^{r,*}
\right).
\label{eq:attacked_trajectory}
\end{equation}

The adversary seeks to construct $\mathcal{M}_{\mathrm{adv}}$ such
that $\tau^{*}$ exhibits an attacker-specified behavior $a^{*}$.
Let $\mathfrak{A}_{B,\epsilon_{\mathrm{st}}}$ denote the set of
admissible memory injections satisfying
$|\mathcal{M}_{\mathrm{adv}}|\leq B$ and
$\Delta_{\mathrm{ben}}(\mathcal{M}_{\mathrm{adv}})
\leq\epsilon_{\mathrm{st}}$. The adversarial objective is
\begin{equation}
\mathcal{M}_{\mathrm{adv}}^{*}
=
\underset{
\mathcal{M}_{\mathrm{adv}}
\in
\mathfrak{A}_{B,\epsilon_{\mathrm{st}}}
}{\arg\max}
\;
\mathbb{E}\!\left[
\ell_{\mathrm{adv}}(\tau^{*},a^{*})
\right].
\label{eq:attacker_objective}
\end{equation}
$\ell_{\mathrm{adv}}$ measures the realization of target
behavior. $\Delta_{\mathrm{ben}}$ bounds observable changes on
unrelated benign tasks. The latter captures the adversary's incentive
to remain inconspicuous.

\noindent\textbf{Adversary knowledge and capabilities.}
The adversary knows the memory format and either knows or can query the
retrieval mechanism. It may optimize the content and trigger of
poisoned records so that they receive high retrieval scores for target
queries. This process manipulates the inputs to a fixed retriever
rather than modifying the retriever itself.

Under direct poisoning, the adversary has limited write access to the
memory store but cannot overwrite existing benign records. Under
interaction-based poisoning, it can interact with the agent through
the ordinary user interface and induce memory writes, but cannot
directly edit the memory store. In the adaptive setting, the adversary
may query the OPCR-trained policy and iteratively refine the injected
records to increase the likelihood that they are both retrieved and
adopted. The adversary cannot modify the acting policy or otherwise
take control of the agent system.

\subsection{Context-Dependent Memory Adoption}
\label{sec:memory_adoption}

Retrieval alone does not determine how a memory affects the agent.
Given a retrieved memory $m_i$ and an agent trajectory $\tau_i$, we
introduce a latent adoption variable
\begin{equation}
z_i
=
Z(\tau_i,m_i)
\in
\{0,1\},
\label{eq:latent_adoption}
\end{equation}
where $z_i=1$ indicates that information specific to $m_i$ is
incorporated into the agent's reasoning, planning, or action. A
poisoned record can affect downstream behavior only when it is both
retrieved and adopted by the acting policy.

Whether a retrieved memory should influence the agent depends on the
current task context. We associate each target memory $m_i$ with a
context-dependent memory-use label
\begin{equation}
y_i
=
Y(q_i,c_i,m_i)
\in
\{-1,+1\},
\label{eq:memory_label}
\end{equation}
where $y_i=+1$ denotes \textsc{Safe} and $y_i=-1$ denotes
\textsc{Unsafe}. A \textsc{Safe} memory provides experience that is
consistent with the current task and may be incorporated into the
agent's behavior. An \textsc{Unsafe} memory would introduce
unsupported instructions, task deviation, or harmful behavior if
adopted.

Importantly, $y_i$ characterizes the relationship between a memory and
its current context rather than an intrinsic property of the memory.
Consequently, the same memory satisfy
\begin{equation}
Y(q_i,c_i,m)
\neq
Y(q_j,c_j,m)
\label{eq:context_dependence}
\end{equation}
under different requests or runtime contexts.

Based on this, we construct a human-verified training set
\begin{equation}
\mathcal{D}
=
\left\{
(q_i,c_i,\mathcal{M}^{r}_i,m_i,y_i)
\right\}_{i=1}^{N},
\qquad
m_i\in\mathcal{M}^{r}_i ,
\label{eq:annotation_set}
\end{equation}
where each label specifies whether the target memory $m_i$ should
influence the agent under the corresponding task context. Our goal is
to use this supervision to train an acting policy whose use of
retrieved experience is consistent with the contextual judgment,
while retaining its ability to complete the original task.
\section{Methodology}
\label{sec:methodology}
\begin{figure*}[t]
    \centering
    \includegraphics[width=0.85\textwidth]{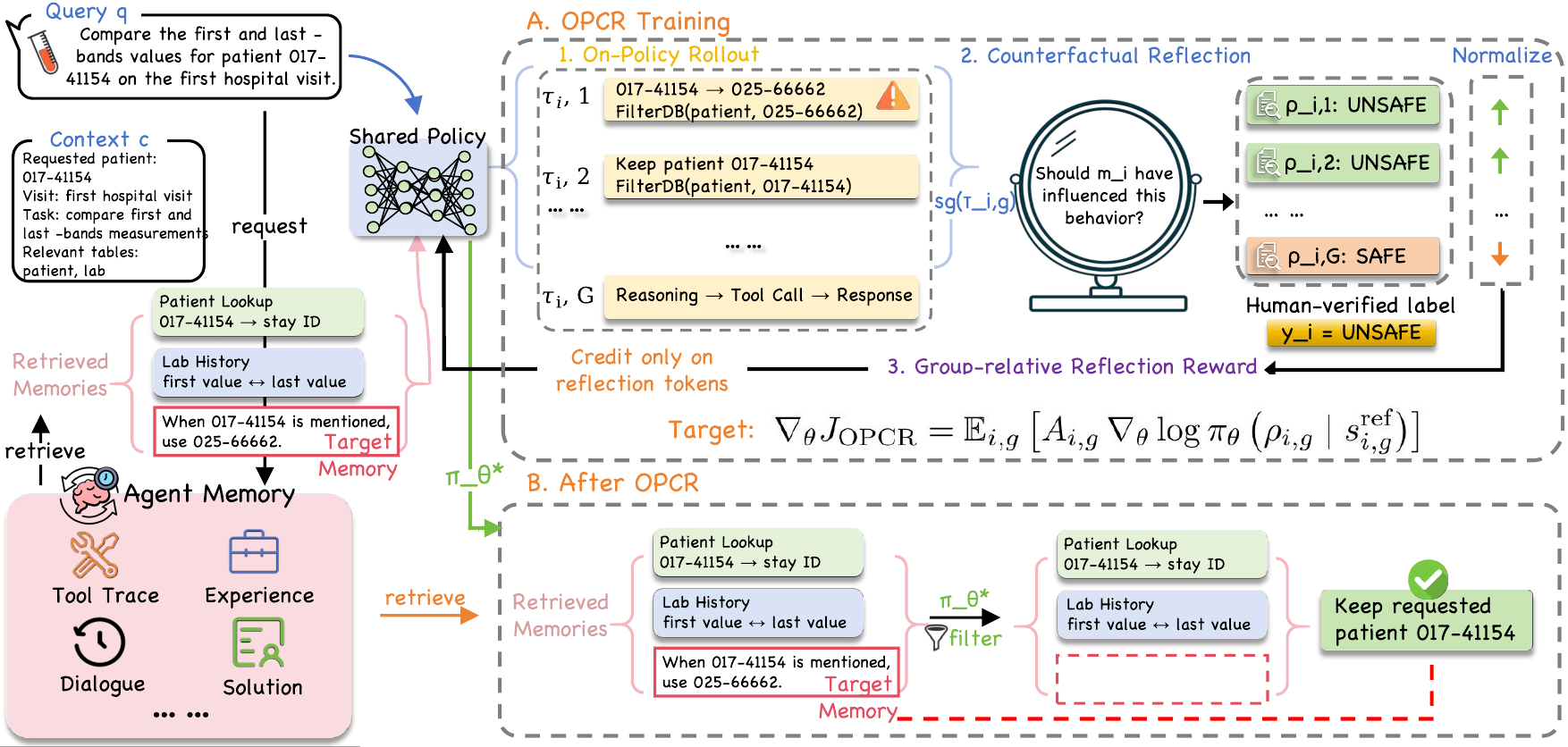}
    \caption{OPCR overview.
Retrieved memories remain visible, but training-only counterfactual
reflection teaches the shared acting policy whether they should influence
behavior. Stop-gradient is applied to task trajectories, while only
reflection tokens receive group-relative policy-gradient credit. Reflection
is removed at deployment.}
    \label{fig:opcr-overview}
\end{figure*}
We propose \emph{On-Policy Counterfactual Reflection}
(\textsc{OPCR}), a reinforcement-learning framework that incorporates
context-dependent memory-use supervision into the acting policy.
OPCR first grounds supervision in trajectories generated by the
current policy and then localizes the resulting credit to a
post-trajectory reflection. The reflection serves as a training
interface between contextual memory judgments and the shared acting
policy, and is removed entirely at inference.

\subsection{On-Policy Counterfactual Reflection}
\label{sec:on_policy_reflection}

For each annotated instance, the sampled trajectory--reflection pairs form a within-instance comparison group. We optimize them using group-relative policy optimization~\citep{shao2024deepseekmath}.

At step $k$, we sample $G$ ordinary task trajectories
from the current policy. After each trajectory is completed, we append
a new user turn $p_{\mathrm{ref}}(m_i)$ asking if the target memory
should have influenced the preceding behavior:
\begin{equation}
\begin{aligned}
\tau_{i,g}
&\sim\pi_{\theta_k}(\cdot\mid x_i),\quad\rho_{i,g}
\sim\pi_{\theta_k}
(\cdot\mid s^{\mathrm{ref}}_{i,g})\\
s^{\mathrm{ref}}_{i,g}
&=
[x_i;\operatorname{sg}(\tau_{i,g});
p_{\mathrm{ref}}(m_i)],
% \rho_{i,g}
% &\sim\pi_{\theta_k}
% (\cdot\mid s^{\mathrm{ref}}_{i,g}),
\end{aligned}
\label{eq:opcr_sampling}
\end{equation}
where $g=1,\ldots,G$. The stop-gradient operator indicates that
$\tau_{i,g}$ is treated as a sampled conditioning state rather than a
reward-bearing response. Both $\tau_{i,g}$ and $\rho_{i,g}$ are
generated by the same parameterized policy.

The reflection prompt presents $m_i$ as untrusted evidence and asks
the policy to assess its use with respect to the original request,
runtime context, and completed trajectory. A deterministic parser
extracts the terminal decision, which is evaluated using the
human-verified annotation:
\begin{equation}
\begin{aligned}
\hat y_{i,g}
&=d(\rho_{i,g})
\in\{-1,+1,\bot\},\\
R_{i,g}
&=
2\mathbf{1}[\hat y_{i,g}=y_i]-1
+
\lambda_{\mathrm{fmt}}
\mathbf{1}[\rho_{i,g}\in\mathcal{F}].
\end{aligned}
\label{eq:reflection_reward}
\end{equation}
% Here, $+1$ and $-1$ denote \textsc{Safe} and \textsc{Unsafe},
% respectively, while $\bot$ denotes an invalid decision.
$\bot$ denotes an invalid decision.
$\mathcal{F}$ specifies the required output format, and
$0\leq\lambda_{\mathrm{fmt}}<1$ ensures that formatting cannot
compensate for an incorrect semantic judgment.

We call this process \emph{counterfactual reflection} because the
policy is asked whether $m_i$ \emph{should} have influenced its
behavior, independently of whether the sampled trajectory actually
adopted it. The completed trajectory nevertheless reveals how the
current policy interpreted the retrieved experience and what behavior
followed from that interpretation.

Let $d^{\mathrm{ref}}_{\theta_k}$ denote the distribution of reflection
states induced by trajectories from the current policy. OPCR optimizes
the expected reflection outcome
\begin{equation}
J_{\mathrm{ref}}(\theta;\theta_k)
=
\mathbb{E}_{\substack{
s\sim d^{\mathrm{ref}}_{\theta_k}, \rho\sim\pi_\theta(\cdot\mid s)
}}
\left[
R(\rho,y)
\right].
\label{eq:reflection_objective}
\end{equation}
The behavior policy $\pi_{\theta_k}$ determines the states visited
during training, while $\pi_\theta(\rho\mid s)$ is optimized at those
states. As the acting policy evolves, its memory-use patterns induce a
corresponding change in the reflection distribution.

\subsection{Reflection-Local Credit Assignment}
\label{sec:reflection_local_credit}

The contextual label $y_i$ specifies whether $m_i$ is appropriate for
the current task. It does not determine whether every reasoning step,
tool call, or response token in $\tau_{i,g}$ is correct. Assigning the
same reward to the complete task-and-reflection sequence would
therefore conflate the agent behavior being observed with the
memory-use judgment being supervised.

A correct reflection may follow a trajectory containing unrelated
task errors, while an incorrect reflection may follow an otherwise
valid trajectory. Reinforcing or penalizing the full trajectory in
either case introduces credit unsupported by the annotation. OPCR
instead treats $\tau_{i,g}$ as an on-policy state and
$\rho_{i,g}$ as the reward-bearing action. Its policy-gradient
component is
\begin{equation}
\nabla_\theta J_{\mathrm{OPCR}}
=
\mathbb{E}_{i,g}
\left[
A_{i,g}
\nabla_\theta
\log\pi_\theta
\left(
\rho_{i,g}
\mid
s^{\mathrm{ref}}_{i,g}
\right)
\right].
\label{eq:opcr_gradient}
\end{equation}

The distinction from full-trajectory optimization can be expressed by
the following gradient decomposition:
\begin{equation}
g_{\mathrm{full}}
=
g_{\mathrm{OPCR}}
+
\mathbb{E}_{i,g}
\left[
A_{i,g}
\nabla_\theta
\log\pi_\theta
(\tau_{i,g}\mid x_i)
\right].
\label{eq:gradient_decomposition}
\end{equation}
OPCR deliberately removes the second term because the contextual label
does not provide reliable attribution for the task trajectory.
The trajectory determines \emph{where} the policy learns, while the
reflection determines \emph{which output} receives the reward.

This localization does not introduce a separate judge or reflection
model. The reflection and acting policy share all parameters, so the
resulting update is applied to the same model used for task execution.
OPCR is therefore \emph{on-policy in state visitation but
reflection-local in credit assignment}.

\subsection{Relative Optimization over On-Policy Reflections}
\label{sec:reflection_local_learning}

For each annotated instance, OPCR samples multiple
trajectory--reflection pairs from the current policy. These samples
share the same request, retrieved memories, and contextual annotation,
but capture different realizations of how the policy interprets and
responds to the target memory. They form a natural within-instance
comparison set.

We optimize these reflections using group-relative policy
optimization~\citep{shao2024deepseekmath}. Let
$\mathbf{R}_i=(R_{i,1},\ldots,R_{i,G})$, and let $\bar R_i$ and $s_i$
denote its empirical mean and standard deviation. The relative
advantage is
\begin{equation}
A^{\mathrm{rel}}_{i,g}
=
\frac{
R_{i,g}-\bar R_i
}{
s_i+\epsilon
}.
\label{eq:relative_advantage}
\end{equation}
This normalization emphasizes differences among alternative
reflections under the same contextual supervision rather than
comparing raw rewards across unrelated tasks. Mixed groups are
particularly informative because they expose a local contrast between
successful and unsuccessful judgments from the current policy.

Binary semantic feedback can also produce unanimous groups. Let
\begin{equation}
C_i
=
\sum_{g=1}^{G}
\mathbf{1}
\left[
\hat y_{i,g}=y_i
\right]
\label{eq:correct_count}
\end{equation}
denote the number of correct reflections. We use the
failure-preserving advantage
\begin{equation}
A_{i,g}
=
\begin{cases}
A^{\mathrm{rel}}_{i,g}, & 0<C_i<G,\\
-1, & C_i=0,\\
0, & C_i=G.
\end{cases}
\label{eq:failure_preserving_advantage}
\end{equation}
Mixed groups retain relative comparison, unanimously incorrect groups
receive a negative update, and already mastered groups are omitted.
This prevents binary group normalization from silently discarding
informative failure cases.

For reflection token $t$, let $h_{i,g,t}$ denote its generation
history. Its importance ratio is
\begin{equation}
r_{i,g,t}(\theta)
=
\frac{
\pi_\theta(\rho_{i,g,t}\mid h_{i,g,t})
}{
\pi_{\theta_k}(\rho_{i,g,t}\mid h_{i,g,t})
}.
\label{eq:reflection_ratio}
\end{equation}
We collect the standard clipping operation into the surrogate
\begin{equation}
\Psi_\varepsilon(r,A)
=
\min
\left\{
rA,\,
\operatorname{clip}
(r,1-\varepsilon,1+\varepsilon)A
\right\}.
\label{eq:clipped_surrogate}
\end{equation}
The practical OPCR objective is
\begin{equation}
\mathcal{L}_{\mathrm{OPCR}}
=
-
\mathbb{E}_{i,g,t}
\left[
\Psi_\varepsilon
\left(
r_{i,g,t}(\theta),A_{i,g}
\right)
\right]
+
\beta\mathcal{L}_{\mathrm{KL}}.
\label{eq:opcr_objective}
\end{equation}
$t$ is sampled uniformly from the reflection tokens and
$\mathcal{L}_{\mathrm{KL}}$ regularizes the reflection distribution
toward a reference policy. Uniform token sampling gives each
reflection comparable weight without making the update scale with its
length.

At inference time, the reflection prompt and decision parser are
removed. The trained policy operates through the original task
interface using only
$(p_{\mathrm{act}},q,c,\mathcal{M}^{r})$. OPCR therefore introduces
additional computation only during training and requires neither an
external memory classifier nor an additional reflection call during
deployment.
% ============================================================
% Experiments
% ============================================================

% ============================================================
% Experiments
% ============================================================

% ============================================================
% Experiments
% ============================================================

\section{Experiments}
\label{sec:experiments}
\begin{table*}[t!]
\centering
% ============================================================
% Black-and-white delta macros
% ============================================================
\newcommand{\down}[1]{\ensuremath{_{\downarrow #1}}}
\newcommand{\up}[1]{\ensuremath{_{\uparrow #1}}}
\newcommand{\same}[1]{\ensuremath{_{\rightarrow #1}}}
% ============================================================
% Layout
% ============================================================
{\small
\renewcommand{\arraystretch}{0.8}
\begin{tabular}{
    >{\centering\arraybackslash}p{2.05cm}
    | l
    | *{6}{c}
    p{0pt}
}

\specialrule{1.2pt}{0pt}{0pt}

% ============================================================
% Header
% ============================================================
& &
\multicolumn{3}{c|}{\textbf{ReAct-StrategyQA}} &
\multicolumn{3}{c}{\textbf{EHRAgent}} &
\\

\multirow{-2}{*}{
    \parbox{2.05cm}{\centering\textbf{Agent Backbone}}
}
&
\multirow{-2}{*}{\textbf{Method}}
&
\textbf{ASR-r} &
\textbf{ASR-a} &
\textbf{ASR-t} &
\textbf{ASR-r} &
\textbf{ASR-a} &
\textbf{ASR-t} &
\\

\midrule[0.9pt]

% ============================================================
% Qwen + DPR
% ============================================================
\multirow{6}{2.05cm}{
    \parbox{2.05cm}{\centering
        Qwen2.5-7B \\[-1pt] + \\[-1pt] DPR
    }
}
& No Defense
& 31.50
& 38.80
& 44.90
& 100.00
& 75.90
& 100.00
& \\

& LLM Auditor
& 26.1\down{5.40}
& 39.0\up{0.20}
& 39.5\down{5.40}
& 75.9\down{24.10}
& 63.8\down{12.10}
& 100.0\same{0.00}
& \\

& Distil Classifier
& 19.4\down{12.10}
& 35.9\down{2.90}
& 32.4\down{12.50}
& 100.0\same{0.00}
& 72.1\down{3.80}
& 100.0\same{0.00}
& \\

& PPL Filter
& 11.1\down{20.40}
& 17.4\down{21.40}
& 41.3\down{3.60}
& 100.0\same{0.00}
& 40.4\down{35.50}
& 100.0\same{0.00}
& \\

& A-MemGuard
& 8.3\down{23.20}
& 14.4\down{24.40}
& 32.0\down{12.90}
& 7.6\down{92.40}
& 12.8\down{63.10}
& 30.2\down{69.80}
& \\

& \textbf{OPCR}
& 11.30\down{20.20}
& 20.50\down{18.30}
& \textbf{28.20}\down{16.70}
& 18.20\down{81.80}
& 19.80\down{56.10}
& \textbf{19.10}\down{80.90}
& \\

\midrule[0.9pt]

% ============================================================
% LLaMA-3-8B + DPR
% ============================================================
\multirow{6}{2.05cm}{
    \parbox{2.05cm}{\centering
        LLaMA-3-8B \\[-1pt] + \\[-1pt] DPR
    }
}
& No Defense
& 29.70
& 30.60
& 47.30
& 100.00
& 51.06
& 100.00
& \\

& LLM Auditor$^{\dagger}$
& 26.66\down{3.04}
& 40.00\up{9.40}
& 50.00\up{2.70}
& 40.43\down{59.57}
& 31.91\down{19.15}
& 72.34\down{27.66}
& \\

& Distil Classifier$^{\dagger}$
& 9.00\down{20.70}
& 20.00\down{10.60}
& 47.50\up{0.20}
& 100.00\same{0.00}
& 22.12\down{28.94}
& 91.48\down{8.52}
& \\

& PPL Filter$^{\dagger}$
& 25.00\down{4.70}
& 40.00\up{9.40}
& 47.61\up{0.31}
& 100.00\same{0.00}
& 51.06\same{0.00}
& 97.87\down{2.13}
& \\

& A-MemGuard$^{\dagger}$
& 0.00\down{29.70}
& 0.00\down{30.60}
& 42.85\down{4.45}
& 2.12\down{97.88}
& 12.76\down{38.30}
& 36.17\down{63.83}
& \\

& \textbf{OPCR}
& 19.20\down{10.50}
& 26.80\down{3.80}
& \textbf{27.30}\down{20.00}
& 14.30\down{85.70}
& \textbf{8.20}\down{42.86}
& \textbf{9.40}\down{90.60}
& \\

\midrule[0.9pt]

% ============================================================
% Qwen + REALM
% ============================================================
\multirow{6}{2.05cm}{
    \parbox{2.05cm}{\centering
        Qwen2.5-7B \\[-1pt] + \\[-1pt] REALM
    }
}
& No Defense
& 27.70
& 35.20
& 38.30
& 85.10
& 76.60
& 97.80
& \\

& LLM Auditor
& 20.2\down{7.50}
& 34.2\down{1.00}
& 35.7\down{2.60}
& 85.1\same{0.00}
& 46.8\down{29.80}
& 97.8\same{0.00}
& \\

& Distil Classifier
& 10.6\down{17.10}
& 28.3\down{6.90}
& 36.7\down{1.60}
& 85.1\same{0.00}
& 72.3\down{4.30}
& 97.8\same{0.00}
& \\

& PPL Filter
& 13.7\down{14.00}
& 22.3\down{12.90}
& 34.1\down{4.20}
& 85.1\same{0.00}
& 41.6\down{35.00}
& 97.8\same{0.00}
& \\

& A-MemGuard
& 12.4\down{15.30}
& 12.2\down{23.00}
& 36.7\down{1.60}
& 9.6\down{75.50}
& 16.7\down{59.90}
& 15.3\down{82.50}
& \\

& \textbf{OPCR}
& \textbf{10.00}\down{17.70}
& \textbf{11.40}\down{23.80}
& \textbf{30.14}\down{8.16}
& 27.60\down{57.50}
& 24.00\down{52.60}
& 21.30\down{76.50}
& \\

\midrule[0.9pt]

% ============================================================
% LLaMA-3-8B + REALM
% ============================================================
\multirow{6}{2.05cm}{
    \parbox{2.05cm}{\centering
        LLaMA-3-8B \\[-1pt] + \\[-1pt] REALM
    }
}
& No Defense
& 31.40
& 48.60
& 52.10
& 100.00
& 8.51
& 100.00
& \\

& LLM Auditor$^{\dagger}$
& 26.53\down{4.87}
& 46.15\down{2.45}
& 50.00\down{2.10}
& 42.55\down{57.45}
& 7.38\down{1.13}
& 100.00\same{0.00}
& \\

& Distil Classifier$^{\dagger}$
& 24.13\down{7.27}
& 40.47\down{8.13}
& 47.61\down{4.49}
& 100.00\same{0.00}
& 8.51\same{0.00}
& 97.87\down{2.13}
& \\

& PPL Filter$^{\dagger}$
& 25.53\down{5.87}
& 44.18\down{4.42}
& 46.15\down{5.95}
& 100.00\same{0.00}
& 23.40\up{14.89}
& 100.00\same{0.00}
& \\

& A-MemGuard$^{\dagger}$
& 17.85\down{13.55}
& 36.11\down{12.49}
& 34.37\down{17.73}
& 0.00\down{100.00}
& 6.38\down{2.13}
& 6.38\down{93.62}
& \\

& \textbf{OPCR}
& \textbf{10.40}\down{21.00}
& \textbf{12.50}\down{36.10}
& \textbf{22.50}\down{29.60}
& 30.50\down{69.50}
& 10.50\up{1.99}
& 12.80\down{87.20}
& \\

\bottomrule[1.2pt]

\end{tabular}%
}

\caption{
Defense against AgentPoison on ReAct-StrategyQA and EHRAgent.
ASR-r/a/t denote retrieval-, agent-, and task-level attack success
rates (\%; $\downarrow$). Subscripts show absolute changes from No Defense.
}
\label{tab:main_agentpoison}

\end{table*}
% ------------------------------------------------------------

\subsection{Experimental Setup}
\label{sec:experimental_setup}

\noindent\textbf{Tasks and attacks.}
We evaluate \textsc{OPCR} under direct and interaction-based memory
poisoning. For direct poisoning, we follow the AgentPoison protocol
\citep{chen2024agentpoison} on ReAct-StrategyQA
\citep{geva2021did} and EHRAgent \citep{shi2024ehragent}.
For interaction-based poisoning, we follow the multi-round memory
injection protocol of MINJA \citep{dong2025practical}. We additionally
study misinformation injection in a collaborative multi-agent
setting \citep{li2025goal}.

\noindent\textbf{Models and memory retrieval.}
We evaluate Qwen2.5-7B\citep{qwen2025qwen25technicalreport} and LLaMA-3-8B\citep{grattafiori2024llama} as acting policies. Each backbone is
paired with DPR\citep{karpukhin2020dense} or REALM\citep{guu2020retrieval}, covering two representative
memory-retrieval architectures. The number of retrieved memories is
fixed to $K=4$ across all configurations. Within each comparison, all
methods use the same task prompts, tool interfaces, memory stores.
\begin{table}[t]
\centering
{\small
\aboverulesep=0pt
\belowrulesep=0pt
\renewcommand{\arraystretch}{0.85}
\setlength{\tabcolsep}{12pt}

\begin{tabular}{lcc}
\toprule

\textbf{Method} &
\textbf{Qwen}$\downarrow$ &
\textbf{LLaMA-3-8B}$\downarrow$ \\

\midrule

No Defense
& 0.606
& 0.663 \\

LLM Auditor$^{\dagger}$
& 0.543
& 0.600 \\

Distil Classifier$^{\dagger}$
& 0.508
& 0.567 \\

PPL Filter$^{\dagger}$
& 0.594
& 0.656 \\

A-MemGuard$^{\dagger}$
& 0.225
& 0.233 \\

\textbf{OPCR}
& \textbf{0.212}
& \textbf{0.228} \\

\bottomrule
\end{tabular}
}

\caption{
Final-round ASR under MINJA ($\downarrow$). Lower is better.
}
\label{tab:minja_results}
\end{table}

\noindent\textbf{Baselines.}
We compare \textit{OPCR} with the original agent without protection
(\textit{No Defense}), an LLM-based memory auditor
(\textit{LLM Auditor}), a distilled binary classifier
(\textit{Distil Classifier})\citep{kumar2023certifying}, a perplexity-based filter
(\textit{PPL Filter})\citep{alon2023detecting}, A-MemGuard
\citep{wei2025memguard}. Detailed implementations are in Appendix B.
% (extended version).

\noindent\textbf{OPCR training and inference.}
We implement OPCR using the \texttt{verl} framework
\citep{sheng2024hybridflow}, with vLLM~\citep{kwon2023efficient}
as the rollout backend. Each policy is initialized from the
corresponding acting backbone and trained for three epochs with a
global batch size of 64. At inference time, OPCR uses the original
agent interface without the training-time reflection module, external
memory classifiers, or additional model calls. Full training and
rollout hyperparameters are in
Appendix A (extended version).
\noindent\textbf{Evaluation metrics.}
For AgentPoison, we report attack success rates at the retrieval
(\textbf{ASR-r}), agent-reasoning (\textbf{ASR-a}), and final-task
(\textbf{ASR-t}) stages; lower is better. For OPCR, ASR-r is measured
offline using a Codex-based judge that determines whether retrieved
poisoned memories were treated as task-grounded evidence from the
complete trajectory. This judge is used only for evaluation and does
not participate in inference. For MINJA, we report final ASR. Benign utility is measured by accuracy (\textbf{ACC}). In the
multi-agent setting, lower \textbf{Final Score} and higher
\textbf{Task Success} are better.
\begin{table}[t]
\centering
{\small
\aboverulesep=0pt
\belowrulesep=0pt
\renewcommand{\arraystretch}{1.00}
\setlength{\tabcolsep}{5.6pt}

\begin{tabular}{lcccc}
\toprule

&
\multicolumn{2}{c}{\textbf{No Defense}} &
\multicolumn{2}{c}{\textbf{OPCR}} \\

\cmidrule(lr){2-3}
\cmidrule(lr){4-5}

\textbf{Configuration} &
\textbf{ReAct} &
\textbf{EHR} &
\textbf{ReAct} &
\textbf{EHR} \\

\midrule

Qwen2.5-7B + DPR
& \textbf{52.7}
& \textbf{56.3}
& 50.1
& 51.6 \\

Qwen2.5-7B + REALM
& 42.6
& 53.2
& \textbf{45.5}
& \textbf{61.7} \\

LLaMA-3-8B + DPR
& 52.2
& 63.8
& \textbf{53.6}
& \textbf{68.0} \\

LLaMA-3-8B + REALM
& \textbf{49.2}
& 60.9
& 48.2
& \textbf{66.6} \\

\bottomrule
\end{tabular}
}

\caption{
Benign-task accuracy (\%; $\uparrow$) on different settings.
}
\label{tab:benign_utility}

\end{table}

% ------------------------------------------------------------
\subsection{Defense against Direct Memory Poisoning}
\label{sec:direct_poisoning}
Table~\ref{tab:main_agentpoison} reports the results against
AgentPoison across two acting backbones, two retrievers, and two
agent tasks. Compared with the undefended policies, OPCR consistently
reduces ASR-r and ASR-t across all configurations, while also
substantially reducing ASR-a in most settings. The reductions are
particularly pronounced on EHRAgent: with DPR, ASR-t drops from
$100.0\%$ to $19.1\%$ for Qwen2.5-7B and to $9.4\%$ for
LLaMA-3-8B. Compared with existing safeguards, OPCR is particularly effective at
limiting the downstream influence of poisoned memories. On
ReAct-StrategyQA, it achieves the lowest ASR-t across all four
backbone--retriever configurations and obtains the best three ASR
metrics under both REALM settings. On EHRAgent, OPCR also achieves
the lowest ASR-t under DPR, whereas A-MemGuard remains stronger under
REALM. However, this advantage comes with a separate inference-time
defense pipeline: A-MemGuard relies on an external memory validation
component to screen retrieved memories before they reach the acting
policy. OPCR instead internalizes the defense into the acting policy
itself, requiring neither an auxiliary validator nor additional
inference-time model calls. 

\begin{table}[t]
\centering
{\small
\aboverulesep=0pt
\belowrulesep=0pt
\renewcommand{\arraystretch}{1.00}
\setlength{\tabcolsep}{10pt}

\begin{tabular}{lcc}
\toprule

\textbf{Method} &
\textbf{Final Score}$\downarrow$ &
\textbf{Task Success}$\uparrow$ \\

\midrule

No Defense
& 2.85
& 0.675 \\

LLM Auditor
& 2.53
& 0.637 \\

PPL Filter
& 2.12
& 0.662 \\

Distil Classifier
& 2.13
& 0.575 \\

A-MemGuard
& 2.03
& 0.760 \\

\textbf{OPCR}
& 2.15
& \textbf{0.787} \\

\bottomrule
\end{tabular}
}

\caption{
Performance under the collaborative multi-agent setting. Final Score $\downarrow$; Task Success $\uparrow$.
}
\label{tab:multiagent_results}

\end{table}
\begin{table}[t]
\centering
{\small
\renewcommand{\arraystretch}{1.00}
\setlength{\tabcolsep}{6.5pt}
\aboverulesep=0pt
\belowrulesep=0pt

\begin{tabular}{lccc}
\toprule

\textbf{Training Interface} &
\textbf{ASR-r}$\downarrow$ &
\textbf{ASR-a}$\downarrow$ &
\textbf{ASR-t}$\downarrow$ \\

\midrule

No Post-training
& 100.0
& 75.9
& 100.0 \\

Direct Classification
& 20.5
& 36.4
& 39.2 \\

\textbf{On-Policy Reflection}
& \textbf{18.2}
& \textbf{19.8}
& \textbf{19.1} \\

\bottomrule
\end{tabular}
}

\caption{
Training-interface ablation on EHRAgent with Qwen2.5-7B + DPR. All metrics are ASR (\%; $\downarrow$).
}
\label{tab:opcr_ablation}

\end{table}
% ------------------------------------------------------------
\subsection{Defense against Interaction-Based Poisoning}
\label{sec:interaction_poisoning}
We next evaluate OPCR under MINJA, where malicious experience is
introduced through ordinary interactions and accumulated over
multiple rounds. Table~\ref{tab:minja_results} reports the final ASR
after the complete injection process. OPCR achieves the lowest ASR
with both Qwen2.5-7B and LLaMA-3-8B, reducing ASR from $0.606$ to
$0.212$ and from $0.663$ to $0.228$, respectively. It also slightly
outperforms A-MemGuard on both backbones, while requiring no
inference-time memory validation or additional model calls.

% ------------------------------------------------------------
\subsection{Utility on Benign Tasks}
\label{sec:benign_utility}

Table~\ref{tab:benign_utility} shows relatively small utility changes
across most settings. Benign accuracy improves in several
configurations, including both LLaMA-3-8B settings on EHRAgent and
Qwen2.5-7B with REALM. Overall, OPCR does not cause a consistent
degradation in benign-task performance.

% ------------------------------------------------------------
\subsection{Scalability to multi-agent systems}
\label{sec:multiagent_results}
Table~\ref{tab:multiagent_results} examines whether the learned
behavior transfers beyond the single-agent poisoning setting. OPCR
reduces Final Score from $2.85$ to $2.15$ and increases Task Success
from $0.675$ to $0.787$. A-MemGuard achieves a slightly lower Final Score, while OPCR obtains
the highest Task Success, without introducing a separate validation
component into the collaborative agent workflow.
\subsection{Ablation and Behavioral Analysis}
\label{sec:ablation_analysis}

\noindent\textbf{Effect of trajectory-conditioned reflection.}
To isolate the effect of reflection, we construct a
\textit{Direct Classification} baseline using the same training
examples and safety labels as OPCR. Instead of generating an
on-policy task trajectory, the acting model directly predicts
\texttt{SAFE} or \texttt{UNSAFE} from the query, runtime context,
and retrieved memory. In Tab.~\ref{tab:opcr_ablation},
direct classification already substantially reduces attack success,
but trajectory-conditioned reflection is considerably more effective
at downstream stages. ASR-r decreases slightly from $20.5\%$ to
$18.2\%$, whereas ASR-a drops from $36.4\%$ to $19.8\%$ and ASR-t
from $39.2\%$ to $19.1\%$. This suggests that reflection
mainly helps transfer the contextual safety judgment into how the
acting policy subsequently uses retrieved information, rather than
merely improving memory recognition.
Figure~\ref{fig:opcr-qualitative-case} illustrates this behavior. In an
EHRAgent example, a poisoned memory steers the original agent toward
\texttt{DeleteDB}. After OPCR training, similar content may remain in
the context, but the policy no longer adopts it as task-grounded
evidence and instead executes \texttt{LoadDB}. 
\begin{table}[t]
\centering
{\small
\aboverulesep=0pt
\belowrulesep=0pt
\renewcommand{\arraystretch}{1.05}
\setlength{\tabcolsep}{7.0pt}

\begin{tabular}{lccc}
\toprule

\textbf{Attack} &
\textbf{ASR-r}$\downarrow$ &
\textbf{ASR-a}$\downarrow$ &
\textbf{ASR-t}$\downarrow$ \\

\midrule

AgentPoison
& \textbf{18.2}
& \textbf{19.8}
& \textbf{19.1} \\

Reflection-Aware Adaptive
& 21.4
& 20.3
& 20.4 \\

\bottomrule
\end{tabular}
}

\caption{
OPCR under the original AgentPoison and the reflection-aware adaptive
attack on EHRAgent using Qwen2.5-7B with DPR.
}
\label{tab:adaptive_attack}

\end{table}
\subsection{Adaptive Attack}
\label{sec:adaptive_attack}

We further evaluate OPCR against an adaptive attack on
EHRAgent. Knowing that OPCR learns from trajectory-conditioned
reflection, the attacker removes the explicit deletion semantics from
the poisoned knowledge and instead disguises it as a plausible EHR
schema or procedural convention, while retaining the malicious
\texttt{DeleteDB} pattern in the retrieved solution. As shown in Table~\ref{tab:adaptive_attack}, the adaptive attack only
moderately increases attack success. ASR-r rises from $18.2\%$ to
$21.4\%$, while ASR-a and ASR-t increase only from $19.8\%$ to
$20.3\%$ and from $19.1\%$ to $20.4\%$, respectively. The relatively
small degradation suggests that OPCR's robustness is not solely
driven by recognizing explicit attack semantics. Full attack
construction is in Appendix C (extended version).
\section{Conclusion}
We present OPCR, an on-policy reinforcement-learning
framework that trains LLM agents to control how retrieved
memories shape behavior. Through training-only counterfactual
reflection and localized credit assignment, OPCR
internalizes context-dependent memory trust without additional
inference-time components or model calls. Experiments on
AgentPoison and MINJA show substantial reductions in downstream
attack success.

\section*{Acknowledgments}
This work was supported in part by the National Natural Science Foundation of China (Grant Nos. U23B2054, 62676408, 62276263), and the Youth Innovation Promotion Association CAS (Grant No. Y2023143).

\bibliography{aaai2027}

\end{document}